\documentclass[journal]{IEEEtran}

\usepackage{cite}
\usepackage{graphicx}
\usepackage{subcaption}
\usepackage{amsmath, amsfonts, amssymb}
\usepackage{algorithmic}
\usepackage{algorithm}
\usepackage{array}
\usepackage{textcomp}
\usepackage{stfloats}
\usepackage{url}
\usepackage{verbatim}
\usepackage{multirow}
\usepackage{enumitem}
\usepackage{tabularx}
\usepackage{booktabs}
\usepackage{siunitx}
\usepackage[table]{xcolor}
\usepackage{threeparttable}

\usepackage{hyperref}
\definecolor{custompink}{RGB}{239,118,186}
\hypersetup{
    colorlinks=true,
    linkcolor=blue,
    citecolor=blue,
    filecolor=magenta,
    urlcolor=black
}

\title{FormationSense: Cooperative Anomaly Detection and Resilient Monitoring for Multi-UAV Systems}

\author{Pengyu Wang, Zhaohua Yang, Max Q.-H. Meng, \textit{Fellow, IEEE}, and Ling Shi, \textit{Fellow, IEEE}
\thanks{The work by P. Wang, Z. Yang, and L. Shi is supported by the Hong Kong RGC General Research Fund 16212324.}
\thanks{Pengyu Wang, Zhaohua Yang, and Ling Shi are with the Department of Electronic and Computer Engineering and the Cheng Kar-Shun Robotics Institute, Hong Kong University of Science and Technology, Hong Kong. Ling Shi is also with the Department of Chemical and Biological Engineering, Hong Kong University of Science and Technology. {\tt\small pwangat@connect.ust.hk, zyangcr@connect.ust.hk, eesling@ust.hk}}
\thanks{Max Q.-H. Meng is with the Shenzhen Key Laboratory of Robotics Perception and Intelligence and the Department of Electronic and Electrical Engineering, Southern University of Science and Technology, China. He is also a Professor Emeritus in the Department of Electronic Engineering at The Chinese University of Hong Kong, Hong Kong. {\tt\small max.meng@ieee.org}}
}

\begin{document}

\maketitle

\begin{abstract}

Unmanned aerial vehicles (UAVs) are safety-critical robotic systems increasingly used in field missions due to their advantages in distributed sensing, cooperative operation, and formation-based task execution. However, outdoor UAVs rely heavily on GPS signals and wireless communication channels, which are vulnerable to disturbances and malicious attacks. Anomalies on a single UAV may corrupt its own state estimation and further compromise the integrity of the entire formation. In this paper, we propose a lightweight formation-aware learning framework for GPS attack detection, affected-UAV identification, and formation integrity monitoring. The framework extracts local GPS estimation residuals and inter-UAV formation consistency features, then fuses their temporal and spatial information through a lightweight detector for real-time anomaly identification. A single-UAV detector can identify inconsistencies in its own GPS measurements but cannot directly assess how a suspected localization error relates to the formation. When relative measurements are reliable, formation consistency provides complementary spatial context for identifying the affected UAV and monitoring the formation as a whole. Extensive simulations and real-world three-UAV experiments demonstrate improved detection accuracy, reduced detection delay, accurate affected-UAV identification, and effective formation integrity monitoring.

\end{abstract}

\def\abstractname{Note to Practitioners}
\begin{abstract}
Coordinated drone missions require reliable positioning, yet corrupted GPS measurements from one drone can disrupt the entire team. FormationSense supports automated inspection and monitoring by identifying affected drones and selectively excluding their unreliable GPS measurements. It combines local positioning discrepancies with the team’s relative arrangement, helping distinguish anomaly sources from indirectly affected neighbors. Navigation then continues using camera and inertial sensing, inter-drone ranging, and remaining healthy GPS measurements, with updated estimates supplied to the existing formation controller. Simulations and outdoor experiments demonstrate improved detection and coordinated operation under the evaluated attacks. Deployment requires synchronized measurements, aligned coordinate frames, and representative training data. Performance depends on reliable alternative sensors, while relative geometry alone cannot reveal a shared displacement of the team. Future extensions will address changing formations and sensor recovery, with potential applications to coordinated ground robots and autonomous vehicles.
\end{abstract}

\section{INTRODUCTION}

Unmanned aerial vehicles (UAVs) are aerial robotic platforms capable of operating autonomously or under remote supervision. Owing to their high mobility, rapid deployment, and operational flexibility, UAVs have been increasingly employed in applications such as environmental monitoring, infrastructure inspection, disaster response, and search and rescue~\cite{jadhav2024reinforcement, wang2025coverage, cao2025proximal}. In challenging field environments, however, the limited sensing coverage, endurance, and operational capability of individual UAVs can constrain their effectiveness. Collaborative multi-UAV systems address these limitations by enabling distributed sensing, parallel task execution, and coordinated formation flight, thereby accomplishing complex missions that are difficult or impossible for a single vehicle~\cite{sun2025agile}. Consequently, multi-UAV collaboration has emerged as an important direction for enhancing the efficiency, scalability, and reliability of autonomous field operations.

During field operations, UAVs commonly rely on GPS signals for localization and navigation, while multiple UAVs exchange state and mission information through wireless communication channels to maintain coordinated operation. However, the open and shared nature of these signals and communication channels makes them vulnerable to environmental disturbances, signal interference, and malicious attacks such as spoofing and false-data injection~\cite{kerns2014unmanned, adil2023uav}. Such anomalies may corrupt individual state estimates and further propagate through inter-UAV interactions, potentially compromising the integrity of the entire formation. Therefore, the timely detection of abnormal behaviors, continuous monitoring of formation integrity, and resilient responses to compromised information are essential for ensuring reliable multi-UAV operation in challenging field environments~\cite{daigle2007distributed, sun2025anomaly}.

Existing studies on cyber-physical systems have established various statistical approaches for attack detection and resilient monitoring. Among them, residual-based detectors~\cite{yoon2019towards} assess deviations between predicted and observed system behaviors, with chi-squared and cumulative sum (CUSUM) methods commonly used to identify false-data injection attacks~\cite{murguia2016characterization}. These techniques have also been applied to UAV navigation, where GPS spoofing can be identified through sequential statistical testing~\cite{muniraj2017framework} or adaptive CUSUM schemes~\cite{wan2020safety}. To improve reliability during dynamic flight, innovation-based methods have further incorporated attack isolation while reducing maneuver-induced false alarms~\cite{xiao2022cyber}. Nevertheless, their dependence on predefined thresholds and statistical assumptions can reduce detection effectiveness under changing environmental conditions and stealthy attacks. Furthermore, detectors based on individual UAVs do not directly provide the formation-level context needed to assess how a suspected localization error relates to neighboring vehicles.

To address the limited adaptability of threshold-based statistical detectors, learning-based methods have been increasingly explored for attack detection and anomaly monitoring in cyber-physical systems. By learning from measurements, residuals, or operation data, these methods can capture nonlinear behaviors and complex attack patterns beyond predefined thresholds or explicit attack models. In UAV systems, supervised learning methods have been applied to GPS spoofing detection~\cite{khoei2022comparative}, while neural adaptive schemes have been developed for detecting false-data injection attacks on sensors and actuators~\cite{abbaspour2018neural}. Reinforcement learning has also been studied for UAV security, including deep reinforcement learning-based defense strategies for motion planning~\cite{hickling2023robust}. More recently, interpretable neural networks~\cite{wu2023highly} and our prior QUADFormer framework~\cite{wang2026quadformer} have demonstrated the potential of data-driven models for UAV anomaly and cyberattack detection. Learning-based detection has also been extended to multi-UAV systems. Peng et al.~\cite{peng2024multiscale} incorporated neighboring flight states and relative-position information into a Bayesian graph and Transformer model for distributed swarm fault diagnosis, while Kim and Ahn~\cite{kim2025integrating} aggregated learning-based sensor anomaly results into a swarm-level risk index for decision making. Neither method explicitly combines GPS innovations with deviations from the desired formation for affected-UAV identification and selective GPS isolation. Local innovations reveal measurement inconsistency, while formation relationships provide spatial context for UAV-specific errors but cannot detect a common shift of all position estimates. This complementarity motivates a lightweight formation-aware framework for GPS attack detection, affected-UAV identification, and formation integrity monitoring.

To address the above challenges, this paper proposes a lightweight formation-aware learning framework for attack detection and formation integrity monitoring in multi-UAV systems. The proposed framework jointly exploits local estimation residuals and inter-UAV geometric consistency to detect abnormal behaviors, identify compromised UAVs, and monitor formation-level anomalies. The main contributions of this paper are summarized as follows:
\begin{enumerate}[label=\arabic*)]
\item We formulate the problem of attack detection and formation integrity monitoring for multi-UAV systems by considering both individual state estimation and formation-level geometric consistency.

\item We develop a lightweight formation-aware learning framework that integrates local residual features with inter-UAV consistency features for real-time attack detection and compromised-UAV identification.

\item We validate the proposed framework through simulations and real-world three-UAV experiments, demonstrating improved detection performance, reduced detection delay, accurate compromised-UAV localization, and effective formation monitoring.
\end{enumerate}

The remainder of this paper is organized as follows. Section II introduces the preliminaries and problem formulation. Section III presents the proposed methodology. Section IV reports the experimental results and analysis. Finally, Section V concludes the paper.

\section{PRELIMINARIES}

\subsection{Multi-UAV System Model}

Consider a multi-UAV system consisting of $N$ quadrotor UAVs. Each UAV is equipped with GPS, a stereo camera and an IMU for visual-inertial odometry (VIO), and an ultra-wideband (UWB) module for inter-UAV ranging. For the $i$-th UAV, the nonlinear discrete-time dynamics are
\begin{equation}\label{eq:multi_uav_model}
    x_{i,k+1}=f_i(x_{i,k},u_{i,k})+w_{i,k},
\end{equation}
where $i\in\{1,\ldots,N\}$, $x_{i,k}\in\mathbb{R}^{n_i}$ is the system state, $u_{i,k}$ is the control input, and $w_{i,k}$ is zero-mean process noise with covariance $Q_{i,k}\succeq0$.

Let $p_{i,k}$ denote the position contained in $x_{i,k}$. The GPS and VIO observations, and the UWB range between UAVs $i$ and $j$, are modeled as
\begin{subequations}\label{eq:sensor_measurements}
\begin{align}
    y_{i,k}^{\mathrm{GPS}}
    &=g_i^{\mathrm{GPS}}(x_{i,k})
      +v_{i,k}^{\mathrm{GPS}},\\
    y_{i,k}^{\mathrm{VIO}}
    &=g_i^{\mathrm{VIO}}(x_{i,k})
      +v_{i,k}^{\mathrm{VIO}},\\
    \rho_{ij,k}^{\mathrm{UWB}}
    &=\|p_{i,k}-p_{j,k}\|_2
      +v_{ij,k}^{\mathrm{UWB}}.
\end{align}
\end{subequations}
The measurement functions and noise covariances correspond to their respective sensors. GPS provides a global position reference, VIO provides locally referenced pose estimates, and UWB constrains relative positioning through measured distances. GPS positions and VIO poses are expressed in a common local coordinate frame, with the initial transformations between the UAVs' VIO frames calibrated before flight. The UWB range model assumes that antenna offsets relative to $p_{i,k}$ are calibrated or negligible.

\subsection{Extended Kalman Filter and Residual Generation}

Because an inter-UAV UWB measurement depends on the states of both participating UAVs, a cooperative extended Kalman filter (EKF) estimates the stacked state
$X_k=\operatorname{col}(x_{1,k},\ldots,x_{N,k})$.
Let $Y_k$ collect the available GPS, VIO, and UWB measurements aligned with update epoch $k$, with measurement model $Y_k=g(X_k)+V_k$. Unavailable measurements are omitted from the corresponding update. Given the previous estimate, the prediction step is
\begin{subequations}\label{eq:ekf_prediction}
\begin{align}
    \hat{X}_{k|k-1}
    &=f(\hat{X}_{k-1|k-1},U_{k-1}),\\
    P_{k|k-1}
    &=F_{k-1}P_{k-1|k-1}F_{k-1}^{T}+Q_{k-1},
\end{align}
\end{subequations}
where $f$ stacks the individual transition models, $U_{k-1}$ stacks their control inputs, and
$F_{k-1}=\nabla_X f(\hat{X}_{k-1|k-1},U_{k-1})$.

For the measurements available at time $k$, the innovation covariance and Kalman gain are
\begin{subequations}\label{eq:ekf_update}
\begin{align}
    S_k&=H_kP_{k|k-1}H_k^T+R_k,\\
    K_k&=P_{k|k-1}H_k^TS_k^{-1},
\end{align}
\end{subequations}
where $H_k=\nabla_X g(\hat{X}_{k|k-1})$ and $R_k$ is the corresponding measurement-noise covariance. The state estimate is updated by
\begin{equation}
    \hat{X}_{k|k}
    =
    \hat{X}_{k|k-1}
    +
    K_k\bigl[Y_k-g(\hat{X}_{k|k-1})\bigr].
\end{equation}

For anomaly detection, the local residual of UAV $i$ is specifically defined using its received GPS measurement before the corresponding update:
\begin{equation}\label{eq:local_residual}
    r_{i,k}
    =
    y_{i,k}^{\mathrm{GPS}}
    -
    g_i^{\mathrm{GPS}}(\hat{x}_{i,k|k-1}).
\end{equation}
Here, $\hat{x}_{i,k|k-1}$ is the UAV state block of the cooperative prediction. This residual reflects the inconsistency~\cite{yang2023lasso} between the received GPS measurement and the predicted measurement. The corresponding innovation covariance is
\begin{equation}\label{eq:gps_innovation_covariance}
    S_{i,k}^{\mathrm{GPS}}
    =
    H_{i,k}^{\mathrm{GPS}}
    P_{ii,k|k-1}
    (H_{i,k}^{\mathrm{GPS}})^T
    +
    R_{i,k}^{\mathrm{GPS}},
\end{equation}
where $P_{ii,k|k-1}$ is the covariance block of UAV $i$ within the joint predicted covariance and
$H_{i,k}^{\mathrm{GPS}}
=\nabla_{x_i}g_i^{\mathrm{GPS}}(\hat{x}_{i,k|k-1})$.
The GPS residual remains available for monitoring when a numerical GPS measurement is received, even if that measurement is excluded from navigation updates.

\subsection{False Data Injection Attack}

This paper considers false-data injection attacks on GPS measurements, including GPS spoofing. Under attack, the GPS measurement of UAV $i$ becomes
\begin{equation}\label{eq:fdi_attack}
    y_{i,k}^{\mathrm{GPS},a}
    =
    g_i^{\mathrm{GPS}}(x_{i,k})
    +
    v_{i,k}^{\mathrm{GPS}}
    +
    a_{i,k},
\end{equation}
where $a_{i,k}$ is the attack-induced bias at the estimator input. When no attack occurs, $a_{i,k}=0$. Under attack, the received GPS value in \eqref{eq:local_residual} is $y_{i,k}^{\mathrm{GPS},a}$. The model concerns erroneous numerical GPS observations rather than measurement loss. VIO and UWB observations are assumed unaffected by the considered GPS attack. A corrupted GPS measurement may bias an individual UAV's state estimate and subsequently affect the cooperative behavior of the formation. Once an anomaly is confirmed, the affected GPS measurement is excluded from subsequent state-estimation updates, while VIO, UWB, and unaffected GPS measurements remain available.

\subsection{Formation Consistency and Problem Formulation}

The formation structure among UAVs is represented by a fixed, connected undirected graph
\begin{equation}
    \mathcal{G}=(\mathcal{V},\mathcal{E}),
\end{equation}
where $\mathcal{V}=\{1,\ldots,N\}$ is the set of UAVs and $\mathcal{E}$ denotes the set of formation edges. For each edge $(i,j)\in\mathcal{E}$, let $\Delta_{ij,k}$ denote the desired relative position of UAV $i$ with respect to UAV $j$ in the common local coordinate frame. Each edge is counted once, with $\Delta_{ji,k}=-\Delta_{ij,k}$ when its orientation is reversed. The formation consistency error is defined as
\begin{equation}\label{eq:formation_error}
    e_{ij,k}^{f}
    =
    (\hat{p}_{i,k}-\hat{p}_{j,k})-\Delta_{ij,k},
\end{equation}
where $\hat{p}_{i,k}$ and $\hat{p}_{j,k}$ are the positions extracted from the current operational cooperative estimate. A formation-level integrity metric is further defined as
\begin{equation}\label{eq:formation_metric}
    M_k
    =
    \frac{1}{|\mathcal{E}|}
    \sum_{(i,j)\in\mathcal{E}}
    \|e_{ij,k}^{f}\|^2.
\end{equation}
Since $M_k$ is computed from estimated positions, it characterizes estimate-based formation consistency rather than directly measured physical formation error. A nonzero edge error can reflect physical displacement, position-estimation error, or both. The objective is to design a lightweight formation-aware detector that uses the GPS residual $r_{i,k}$ and the formation consistency error $e_{ij,k}^{f}$ to detect GPS anomalies, identify the affected UAV, and monitor the estimated formation geometry.

\section{METHODOLOGY}

\begin{figure*}[!t]
    \centering
    \includegraphics[width=\textwidth]{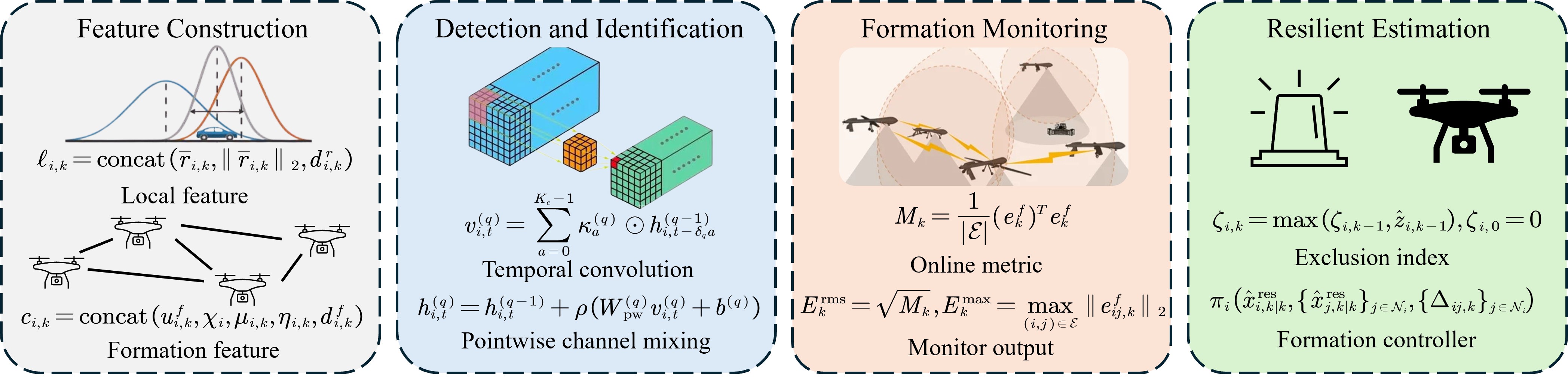}
    \caption{Overview of FormationSense. A lightweight temporal detector
    processes GPS residuals and formation consistency features to detect
    anomalies and identify affected UAVs. Confirmed alarms trigger
    selective GPS isolation, while VIO and UWB support state estimation
    and formation integrity monitoring.}
    \label{fig:formationsense_framework}
\end{figure*}

FormationSense (Fig.~\ref{fig:formationsense_framework}) combines GPS residuals and inter-UAV geometric consistency to identify affected UAVs and selectively isolate their GPS measurements. The cooperative estimator uses VIO, UWB, and unaffected GPS to support the existing formation controller and monitor formation integrity. We assume a fixed connected formation graph, synchronized measurements in a common frame, and sufficiently reliable VIO and UWB aiding. Attacks on VIO, UWB, or inter-UAV communications are outside the scope of this study.

\subsection{Cooperative Residual and Formation Feature Construction}

Using the GPS residual in \eqref{eq:local_residual}, let
$\varepsilon_{i,k}^{-}=x_{i,k}-\hat{x}_{i,k|k-1}$
denote the prediction error in local state coordinates. Under GPS corruption, a first-order expansion gives
\begin{equation}\label{eq:residual_attack_expansion}
    r_{i,k}
    \approx
    H_{i,k}^{\mathrm{GPS}}\varepsilon_{i,k}^{-}
    +
    v_{i,k}^{\mathrm{GPS}}
    +
    a_{i,k}.
\end{equation}
The residual combines prediction uncertainty, measurement noise, and the injected anomaly. Corrupted GPS fused before detection can also affect subsequent predictions, making anomaly signatures dependent on estimator feedback.

To account for GPS measurement scales and nominal uncertainty, the residual is normalized as
\begin{equation}\label{eq:normalized_local_residual}
    \bar{r}_{i,k}
    =
    (S_{i,k}^{\mathrm{GPS}}+\epsilon_r I)^{-\frac{1}{2}}r_{i,k},
\end{equation}
where $S_{i,k}^{\mathrm{GPS}}$ is defined in \eqref{eq:gps_innovation_covariance} and $\epsilon_r>0$ is a regularization constant. This rescales the residual by EKF uncertainty without assuming an exact Gaussian distribution.

The local feature retains residual direction, magnitude, and temporal variation:
\begin{subequations}\label{eq:local_feature_definition}
\begin{align}
    d_{i,k}^{r}
    &=
    \bar{r}_{i,k}-\bar{r}_{i,k-1},\\
    \ell_{i,k}
    &=
    \operatorname{concat}
    \left(
        \bar{r}_{i,k},
        \|\bar{r}_{i,k}\|_2,
        d_{i,k}^{r}
    \right).
\end{align}
\end{subequations}
Here, $\ell_{i,k}\in\mathbb{R}^{2m_i^{\mathrm{GPS}}+1}$, where $m_i^{\mathrm{GPS}}$ is the monitored GPS measurement dimension.

Formation features complement local residuals. Let
$b_{i,k}^{p}=\hat{p}_{i,k}-p_{i,k}$
denote position estimation error. The formation error in \eqref{eq:formation_error} satisfies
\begin{equation}\label{eq:formation_error_decomposition}
    e_{ij,k}^{f}
    =
    \underbrace{
        (p_{i,k}-p_{j,k})-\Delta_{ij,k}
    }_{\text{physical formation deviation}}
    +
    \underbrace{
        b_{i,k}^{p}-b_{j,k}^{p}
    }_{\text{relative estimation error}}.
\end{equation}
Geometric inconsistency may therefore reflect physical displacement, estimation error, or both, requiring joint interpretation with GPS residuals.

For position dimension $d_p$ and oriented incidence matrix
$\mathsf{B}\in\mathbb{R}^{N\times|\mathcal{E}|}$,
the stacked formation error is
\begin{equation}\label{eq:stacked_formation_error}
    e_k^{f}
    =
    (\mathsf{B}^{T}\otimes I_{d_p})\hat{p}_k-\Delta_k.
\end{equation}
Here, $\hat{p}_k$ and $\Delta_k$ stack position estimates and desired relative positions. Each undirected edge is included once; reverse directions satisfy
$e_{ji,k}^{f}=-e_{ij,k}^{f}$ and
$\Delta_{ji,k}=-\Delta_{ij,k}$.

A UAV's GPS anomaly can affect its incident edges, although UWB constraints may attenuate these patterns and cooperative estimation may influence neighboring positions. Since
$\mathsf{B}^{T}\mathbf{1}_N=0$,
relative geometry cannot detect a common translation. Formation features thus complement GPS residuals without providing independent or absolute positioning evidence.

For each edge, define
\begin{equation}\label{eq:edge_inconsistency}
    \gamma_{ij,k}
    =
    \alpha_{ij}\|e_{ij,k}^{f}\|_2,
\end{equation}
where $\alpha_{ij}=\alpha_{ji}>0$ weights the edge contribution according to the formation topology and experimental configuration.

For neighbor set $\mathcal{N}_i$ and degree
$d_i=|\mathcal{N}_i|$, define
\begin{subequations}\label{eq:node_formation_statistics}
\begin{align}
    \mu_{i,k}
    &=
    \frac{1}{d_i}
    \sum_{j\in\mathcal{N}_i}\gamma_{ij,k},\\
    \eta_{i,k}
    &=
    \max_{j\in\mathcal{N}_i}\gamma_{ij,k},\\
    d_{i,k}^{f}
    &=
    \mu_{i,k}-\mu_{i,k-1}.
\end{align}
\end{subequations}
These statistics capture mean and maximum neighboring-edge inconsistency and its temporal change.

Each edge contributes
\begin{equation}
    u_{ij,k}^{f}
    =
    \operatorname{concat}
    \left(
        e_{ij,k}^{f},
        \gamma_{ij,k}
    \right)
    \in\mathbb{R}^{d_p+1}.
\end{equation}
Neighbor features are stacked in ascending UAV-index order and zero-padded to obtain
\begin{equation}
    u_{i,k}^{f}
    \in
    \mathbb{R}^{(d_p+1)d_{\max}},
    \qquad
    d_{\max}=\max_i d_i.
\end{equation}
A binary mask
$\chi_i\in\{0,1\}^{d_{\max}}$
marks occupied neighbor slots. The node-level feature is
\begin{equation}\label{eq:formation_feature_definition}
    c_{i,k}
    =
    \operatorname{concat}
    \left(
        u_{i,k}^{f},
        \chi_i,
        \mu_{i,k},
        \eta_{i,k},
        d_{i,k}^{f}
    \right).
\end{equation}
The mask distinguishes absent edges from existing edges with zero error.

Local and formation features form a causal temporal window:
\begin{subequations}\label{eq:joint_feature_window}
\begin{align}
    \xi_{i,k}
    &=
    \operatorname{concat}
    \left(
        \ell_{i,k},
        c_{i,k}
    \right),\\
    \Xi_{i,k}
    &=
    \left[
        \xi_{i,k-L+1},
        \ldots,
        \xi_{i,k}
    \right].
\end{align}
\end{subequations}
For a common GPS measurement dimension $m$,
\begin{equation}
    \Xi_{i,k}
    \in
    \mathbb{R}^{D\times L},
    \qquad
    D
    =
    2m+(d_p+2)d_{\max}+4.
\end{equation}
Detection runs at monitoring epochs with the required numerical GPS observations; the EKF may process VIO and UWB between these epochs. Windows use only information available by time $k$: GPS residuals precede the corresponding GPS update, while formation features use operational position estimates after the measurement update. Each formation error uses the desired configuration at its corresponding time step. 

\subsection{Lightweight Anomaly Detection and UAV Identification}

Continuous feature channels are standardized using training-set statistics:
\begin{equation}\label{eq:feature_standardization}
    \tilde{\xi}_{i,k}
    =
    (\xi_{i,k}-\mu_{\xi})
    \oslash
    \sqrt{\sigma_{\xi}^{2}+\epsilon_{\xi}},
\end{equation}
where $\oslash$ denotes element-wise division and
$\epsilon_{\xi}>0$ ensures numerical stability.
Statistics use valid entries; padding remains zero and binary masks remain unchanged. Normalization parameters are fixed during validation and deployment.

A pointwise projection maps the standardized features to a hidden representation:
\begin{equation}\label{eq:detector_input_projection}
    h_{i,t}^{(0)}
    =
    \rho
    \left(
        W_{\mathrm{in}}\tilde{\xi}_{i,t}
        +
        b_{\mathrm{in}}
    \right),
\end{equation}
where $W_{\mathrm{in}}\in\mathbb{R}^{C\times D}$,
$C$ is the hidden-channel dimension, and
$\rho(\cdot)$ is a nonlinear activation.

The encoder uses residual depthwise-separable temporal convolutional blocks. In block $q$, depthwise convolution is
\begin{equation}\label{eq:depthwise_temporal_convolution}
    v_{i,t}^{(q)}
    =
    \sum_{a=0}^{K_q-1}
    \kappa_{a}^{(q)}
    \odot
    h_{i,t-\delta_q a}^{(q-1)},
\end{equation}
where $\kappa_a^{(q)}$ contains channel-wise kernel weights, $K_q$ is the kernel size, $\delta_q$ is the dilation, and $\odot$ denotes element-wise multiplication. Pointwise mixing and a residual connection give
\begin{equation}\label{eq:pointwise_channel_mixing}
    h_{i,t}^{(q)}
    =
    h_{i,t}^{(q-1)}
    +
    \rho
    \left(
        W_{\mathrm{pw}}^{(q)}v_{i,t}^{(q)}
        +
        b^{(q)}
    \right),
\end{equation}
where $W_{\mathrm{pw}}^{(q)}$ mixes channels while the residual connection retains the previous representation.

Causal dilated kernels capture short- and longer-term patterns without recurrent or attention-based processing. For $n_c$ blocks, the receptive field is
\begin{equation}\label{eq:temporal_receptive_field}
    R_{\mathrm{enc}}
    =
    1+
    \sum_{q=1}^{n_c}
    (K_q-1)\delta_q,
\end{equation}
where the window satisfies $L\geq R_{\mathrm{enc}}$.

The latest hidden representation and temporal average are pooled as
\begin{equation}\label{eq:temporal_feature_pooling}
    h_{i,k}^{\mathrm{pool}}
    =
    \operatorname{concat}
    \left(
        h_{i,k}^{(n_c)},
        \frac{1}{L}
        \sum_{t=k-L+1}^{k}
        h_{i,t}^{(n_c)}
    \right).
\end{equation}
These summarize recent evidence and persistent behavior, respectively.

A lightweight classification head produces
\begin{subequations}\label{eq:detector_output}
\begin{align}
    o_{i,k}
    &=
    \psi_{\theta_c}
    \left(
        h_{i,k}^{\mathrm{pool}}
    \right),\\
    s_{i,k}
    &=
    \frac{1}{1+\exp(-o_{i,k})},
\end{align}
\end{subequations}
where $\psi_{\theta_c}(\cdot)$ is the head with parameters $\theta_c$, and $s_{i,k}\in[0,1]$ is UAV $i$'s GPS anomaly score. Detector parameters are shared across UAVs, with scores based on local residuals and neighboring formation information.

Depthwise convolution separates temporal extraction from channel mixing, reducing cost relative to standard temporal convolution. With fixed network dimensions, inference cost grows linearly with $L$.

Let $z_{i,k}\in\{0,1\}$ label a GPS anomaly at the window endpoint, according to the attack schedule. Healthy neighbors retain negative labels even when their motion or formation features are affected, distinguishing anomaly sources from indirectly affected UAVs.

For training set $\mathcal{T}$, weighted binary cross-entropy is
\begin{equation}\label{eq:weighted_detection_loss}
\begin{split}
    \mathcal{L}_{\mathrm{det}}
    =
    -\frac{1}{|\mathcal{T}|}
    \sum_{(i,k)\in\mathcal{T}}
    \Big[
        &\omega_1 z_{i,k}\log s_{i,k}\\
        &+
        \omega_0(1-z_{i,k})\log(1-s_{i,k})
    \Big],
\end{split}
\end{equation}
where
\begin{equation}
    \mathcal{T}_c
    =
    \{(i,k)\in\mathcal{T}:z_{i,k}=c\},
    \qquad
    \omega_c
    =
    \frac{|\mathcal{T}|}{2|\mathcal{T}_c|},
\end{equation}
for $c\in\{0,1\}$ when both classes are present. The weights compensate for class imbalance.

An auxiliary identification loss applies when exactly one UAV is affected:
\begin{equation}
    \mathcal{K}_1
    =
    \left\{
        k:\sum_{i=1}^{N}z_{i,k}=1
    \right\}.
\end{equation}
For ground-truth index $i_k^{\star}$,
\begin{equation}\label{eq:identification_training_loss}
    \mathcal{L}_{\mathrm{id}}
    =
    -\frac{1}{|\mathcal{K}_1|}
    \sum_{k\in\mathcal{K}_1}
    \log
    \frac{
        \exp(o_{i_k^{\star},k})
    }{
        \sum_{j=1}^{N}\exp(o_{j,k})
    }.
\end{equation}
This promotes a higher logit for the affected UAV. Multi-UAV anomalies contribute through binary detection loss; relative ranking alone cannot distinguish healthy from anomalous formations.

The complete objective is
\begin{equation}\label{eq:total_training_objective}
    \mathcal{L}
    =
    \mathcal{L}_{\mathrm{det}}
    +
    \lambda_{\mathrm{id}}\mathcal{L}_{\mathrm{id}}
    +
    \lambda_{\mathrm{reg}}\|\theta\|_2^2,
\end{equation}
where $\theta$ contains all detector parameters, and
$\lambda_{\mathrm{id}}\geq0$ and
$\lambda_{\mathrm{reg}}\geq0$ weight identification and regularization. The identification term is omitted when $\mathcal{K}_1$ is empty.

Training, validation, and test splits are separated by complete flights before window construction. Training includes nominal maneuvers, benign disturbances, GPS anomalies, and post-isolation operation. A still-corrupted GPS source retains its anomaly label even after formation operation returns to normal.

Inference begins after $L$ valid feature samples; earlier instantaneous decisions are zero in the persistence rule. The instantaneous decision is
\begin{equation}\label{eq:instantaneous_anomaly_decision}
    d_{i,k}
    =
    \mathbf{1}\{s_{i,k}>\tau\},
\end{equation}
where $\tau\in(0,1)$ is the score threshold. A causal persistence rule suppresses isolated fluctuations:
\begin{equation}\label{eq:persistent_anomaly_decision}
    \hat{z}_{i,k}
    =
    \mathbf{1}
    \left\{
        \sum_{a=0}^{J-1}d_{i,k-a}
        \geq B
    \right\},
\end{equation}
where $J$ is the decision-window length and
$1\leq B\leq J$ is the required positive count. Validation flights determine $\tau$, $J$, and $B$ to balance detection, false alarms, and delay.

The team score and identified anomaly set are
\begin{subequations}\label{eq:team_identification}
\begin{align}
    s_k^{\mathrm{team}}
    &=
    \max_{i\in\mathcal{V}}s_{i,k},\\
    \hat{\mathcal{A}}_k
    &=
    \left\{
        i\in\mathcal{V}:\hat{z}_{i,k}=1
    \right\}.
\end{align}
\end{subequations}
A confirmed team anomaly occurs when
$\hat{\mathcal{A}}_k\neq\varnothing$. If a single index is required,
\begin{equation}\label{eq:compromised_uav_identification}
    \hat{i}_k
    =
    \begin{cases}
        \displaystyle
        \arg\max_{i\in\hat{\mathcal{A}}_k}s_{i,k},
        & \hat{\mathcal{A}}_k\neq\varnothing,\\[4pt]
        \varnothing,
        & \hat{\mathcal{A}}_k=\varnothing.
    \end{cases}
\end{equation}
Recovery uses individual confirmed alarms $\hat{z}_{i,k}$ to select GPS channels for exclusion.

\subsection{Formation Integrity Monitoring}

Formation integrity is monitored throughout anomaly mitigation. From \eqref{eq:formation_metric}, the estimate-based metric is
\begin{equation}\label{eq:formation_monitoring_vector_form}
    M_k
    =
    \frac{1}{|\mathcal{E}|}
    (e_k^{f})^{T}e_k^{f}.
\end{equation}
Formation errors use the operational cooperative estimate supplied to the controller, which continues incorporating available VIO and UWB after GPS isolation.

Overall and localized deviations are measured by
\begin{subequations}\label{eq:formation_deviation_statistics}
\begin{align}
    E_k^{\mathrm{rms}}
    &=
    \sqrt{M_k},\\
    E_k^{\max}
    &=
    \max_{(i,j)\in\mathcal{E}}
    \|e_{ij,k}^{f}\|_2.
\end{align}
\end{subequations}
RMS summarizes estimated geometric deviation, while the maximum retains large individual-edge errors.

A complementary metric compares UWB ranges with desired edge lengths. Let
$\mathcal{E}_k^{\mathrm{UWB}}\subseteq\mathcal{E}$
contain valid UWB edges, determined by availability, timestamp alignment, and sensor-quality checks rather than agreement with desired lengths. For a nonempty set,
\begin{equation}\label{eq:uwb_formation_metric}
    M_k^{\mathrm{UWB}}
    =
    \frac{1}{|\mathcal{E}_k^{\mathrm{UWB}}|}
    \sum_{(i,j)\in\mathcal{E}_k^{\mathrm{UWB}}}
    \left(
        \rho_{ij,k}^{\mathrm{UWB}}
        -
        \|\Delta_{ij,k}\|_2
    \right)^2.
\end{equation}
This metric does not use position estimates, but may correlate with $M_k$ because UWB also aids estimation. It checks available edge lengths, without assessing unobserved edges or absolute position and orientation.

For admissible RMS deviation $e_{\mathrm{tol}}>0$, define
\begin{equation}\label{eq:formation_degradation_decision}
    \hat{b}_k
    =
    \mathbf{1}\{M_k>\delta_f\},
    \qquad
    \delta_f=e_{\mathrm{tol}}^2.
\end{equation}
The mission tolerance is assessed against nominal tracking errors. When $M_k^{\mathrm{UWB}}$ is available,
\begin{equation}\label{eq:uwb_formation_degradation}
    \hat{b}_k^{\mathrm{UWB}}
    =
    \mathbf{1}\{M_k^{\mathrm{UWB}}>\delta_{\mathrm{UWB}}\},
\end{equation}
where $\delta_{\mathrm{UWB}}$ accounts for nominal ranging uncertainty and admissible edge-length error. An unavailable UWB metric does not indicate a healthy formation.

GPS anomalies may precede geometric deviation, while benign disturbances may increase formation error without GPS anomalies. Thus, UAV-level alarms trigger GPS isolation; $M_k$ and $M_k^{\mathrm{UWB}}$ separately monitor estimated geometry and measured edge lengths.

After isolation, $M_k\leq\delta_f$ indicates admissible estimated geometry. If available,
$M_k^{\mathrm{UWB}}\leq\delta_{\mathrm{UWB}}$
also indicates consistency of measured edge lengths. Neither condition establishes absolute positioning accuracy or restored GPS reliability. Independent reference positions are needed to assess physical recovery separately from estimation error.

\subsection{Detection-Driven Resilient State Estimation}

Confirmed alarms select measurements to prevent further fusion of compromised GPS while maintaining estimation for the existing controller. Following the cooperative EKF in Section~II, available measurements are grouped as
\begin{equation}\label{eq:recovery_measurement_partition}
    Y_k
    =
    \operatorname{col}
    \left(
        Y_k^{\mathrm{GPS}},
        Y_k^{\mathrm{VIO}},
        Y_k^{\mathrm{UWB}}
    \right),
\end{equation}
containing UAV-level GPS and VIO observations and inter-UAV UWB ranges. VIO and UWB are assumed unaffected by the considered GPS attacks and remain available during recovery.

Let $\zeta_{i,k}\in\{0,1\}$ indicate GPS exclusion for UAV $i$ at update $k$. Following nominal initialization,
\begin{equation}\label{eq:gps_isolation_latch}
    \zeta_{i,k}
    =
    \max
    \left(
        \zeta_{i,k-1},
        \hat{z}_{i,k-1}
    \right),
    \qquad
    \zeta_{i,0}=0.
\end{equation}
Without a new detector decision, the alarm input is zero. An alarm at $k-1$ takes effect at update $k$, and isolation remains active for the mission to prevent reduced post-mitigation scores from immediately re-enabling GPS.

The row-selection matrix $T_k$ retains GPS from UAVs with $\zeta_{i,k}=0$ and all available VIO and UWB observations:
\begin{subequations}\label{eq:selected_measurement_model}
\begin{align}
    Y_k^{\mathrm{use}}
    &=
    T_kY_k,\\
    g_k^{\mathrm{use}}(X)
    &=
    T_kg(X),\\
    H_k^{\mathrm{use}}
    &=
    T_kH_k,\\
    R_k^{\mathrm{use}}
    &=
    T_kR_kT_k^{T}.
\end{align}
\end{subequations}
For $\zeta_{i,k}=1$, $T_k$ removes the entire GPS block rather than zeroing its values. All UAVs and available UWB links remain in the cooperative estimate.

The operational EKF continues without reinitialization; $\mathrm{res}$ denotes estimation under measurement selection. Prediction follows \eqref{eq:ekf_prediction} using
$\hat{X}_{k-1|k-1}^{\mathrm{res}}$
and its covariance. For predicted covariance
$P_{k|k-1}^{\mathrm{res}}$, the innovation covariance and gain are
\begin{subequations}\label{eq:resilient_ekf_gain}
\begin{align}
    S_k^{\mathrm{use}}
    &=
    H_k^{\mathrm{use}}
    P_{k|k-1}^{\mathrm{res}}
    (H_k^{\mathrm{use}})^T
    +
    R_k^{\mathrm{use}},\\
    K_k^{\mathrm{use}}
    &=
    P_{k|k-1}^{\mathrm{res}}
    (H_k^{\mathrm{use}})^T
    (S_k^{\mathrm{use}})^{-1}.
\end{align}
\end{subequations}
The state update is
\begin{equation}\label{eq:resilient_state_update}
    \hat{X}_{k|k}^{\mathrm{res}}
    =
    \hat{X}_{k|k-1}^{\mathrm{res}}
    +
    K_k^{\mathrm{use}}
    \left[
        Y_k^{\mathrm{use}}
        -
        g_k^{\mathrm{use}}
        (\hat{X}_{k|k-1}^{\mathrm{res}})
    \right].
\end{equation}
With
$A_k=I-K_k^{\mathrm{use}}H_k^{\mathrm{use}}$,
the Joseph-form covariance update is
\begin{equation}\label{eq:resilient_covariance_update}
\begin{split}
    P_{k|k}^{\mathrm{res}}
    ={}&
    A_kP_{k|k-1}^{\mathrm{res}}A_k^{T}\\
    &+
    K_k^{\mathrm{use}}
    R_k^{\mathrm{use}}
    (K_k^{\mathrm{use}})^T.
\end{split}
\end{equation}

Corrupted GPS may be fused during alarm confirmation. Isolation prevents subsequent fusion but does not instantly remove accumulated estimation errors. Continued operation depends on VIO/UWB quality, availability, and reference-frame alignment. Remaining healthy GPS can preserve a global reference; with all GPS isolated, VIO and UWB support local and relative estimation without guaranteeing long-term global accuracy. State blocks from $\hat{X}_{k|k}^{\mathrm{res}}$ are supplied to the existing formation controller.

Received raw GPS remains available for monitoring after exclusion. Residuals are computed against the operational prediction before measurement fusion, without the corresponding GPS correction; confirmed alarms at $k$ determine GPS selection from update $k+1$ onward.

\section{EXPERIMENTS AND RESULTS}

FormationSense is evaluated through simulation and outdoor three-UAV experiments for GPS anomaly detection, affected-UAV identification, and formation performance after selective GPS isolation.

\subsection{Simulation Experiment}

\begin{figure}[ht]
    \centering
    \subfloat[Three-UAV triangular formation.
    \label{fig:simulation_triangle}]{
        \includegraphics[width=0.92\columnwidth]
        {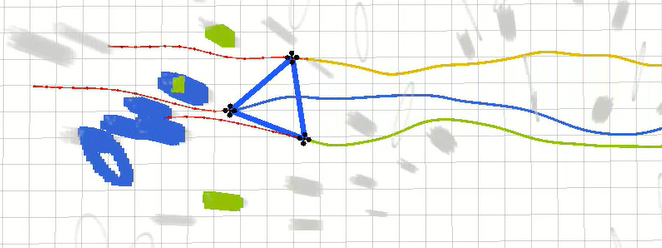}
    }\\[1mm]
    \subfloat[Four-UAV square formation.
    \label{fig:simulation_square}]{
        \includegraphics[width=0.92\columnwidth]
        {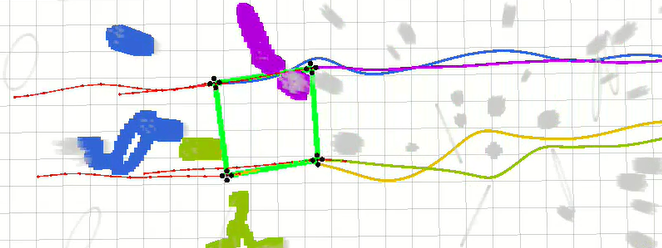}
    }
    \caption{Triangular and square formation navigation in cluttered environments.}
    \label{fig:simulation_formations}
\end{figure}

Three-UAV triangular and four-UAV square formations navigate cluttered environments based on~\cite{quan2023robust}, following assigned trajectories while avoiding obstacles and inter-UAV collisions (Fig.~\ref{fig:simulation_formations}). Quantitative evaluations use the three-UAV configuration; the four-UAV scenario provides an additional visual demonstration.

Each UAV provides GPS position and VIO position and velocity observations, supplemented by UWB ranges between connected pairs. Flights last $45$~s with a sampling interval of $0.1$~s. The noise standard deviations are $0.22$~m for GPS position, $0.06$~m for VIO position, $0.10$~m/s for VIO velocity, and $0.10$~m for UWB ranging. VIO frames are initially aligned to the common navigation frame. VIO and UWB retain their measurement errors but are not targeted by the GPS attacks; the separate high-drift study below further evaluates sensitivity to VIO random-walk error. GPS corruption follows~\eqref{eq:fdi_attack}. The evaluation covers nominal operation and sinusoidal, intermittent, simultaneous two-UAV, and common-mode GPS anomalies. Attack multipliers of $0.4$, $0.6$, $0.8$, and $1.0$ scale a base bias magnitude of $2.5$--$5.0$~m. Matched comparisons share environmental realizations and attack settings.

\begin{figure}[ht]
    \centering
    \subfloat[Triangle without GPS isolation.
    \label{fig:triangle_attack}]{
        \includegraphics[width=0.43\columnwidth]
        {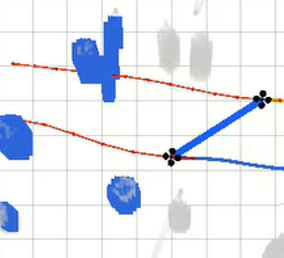}
    }
    \hspace{0.02\columnwidth}
    \subfloat[Triangle with FormationSense.
    \label{fig:triangle_resilient}]{
        \includegraphics[width=0.43\columnwidth]
        {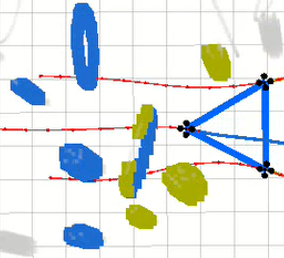}
    }\\[1mm]
    \subfloat[Square without GPS isolation.
    \label{fig:square_attack}]{
        \includegraphics[width=0.43\columnwidth]
        {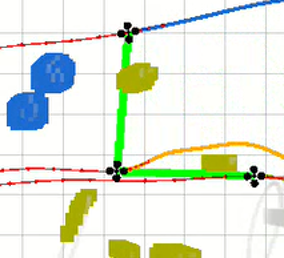}
    }
    \hspace{0.02\columnwidth}
    \subfloat[Square with FormationSense.
    \label{fig:square_resilient}]{
        \includegraphics[width=0.43\columnwidth]
        {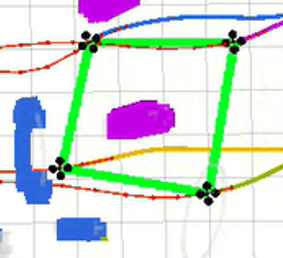}
    }
    \caption{Formation trajectories under GPS corruption without isolation (left) and with FormationSense-based isolation (right).}
    \label{fig:simulation_attack_comparison}
\end{figure}

All closed-loop comparisons use the same cooperative EKF, formation controller, and GPS-isolation mechanism. Confirmed alarms exclude the identified GPS channels starting at the next sample, with isolation latched for the remaining flight. Estimation continues with the available VIO and UWB observations and unflagged GPS measurements; excluded GPS channels remain available for pre-update residual evaluation. Fig.~\ref{fig:simulation_attack_comparison} compares formation trajectories with and without FormationSense-based isolation.

\subsection{Real-world Experiment}

\begin{figure}[ht]
    \centering
    \subfloat[Outdoor three-UAV formation flight.
    \label{fig:outdoor_formation_flight}]{
        \includegraphics[width=0.46\columnwidth]
        {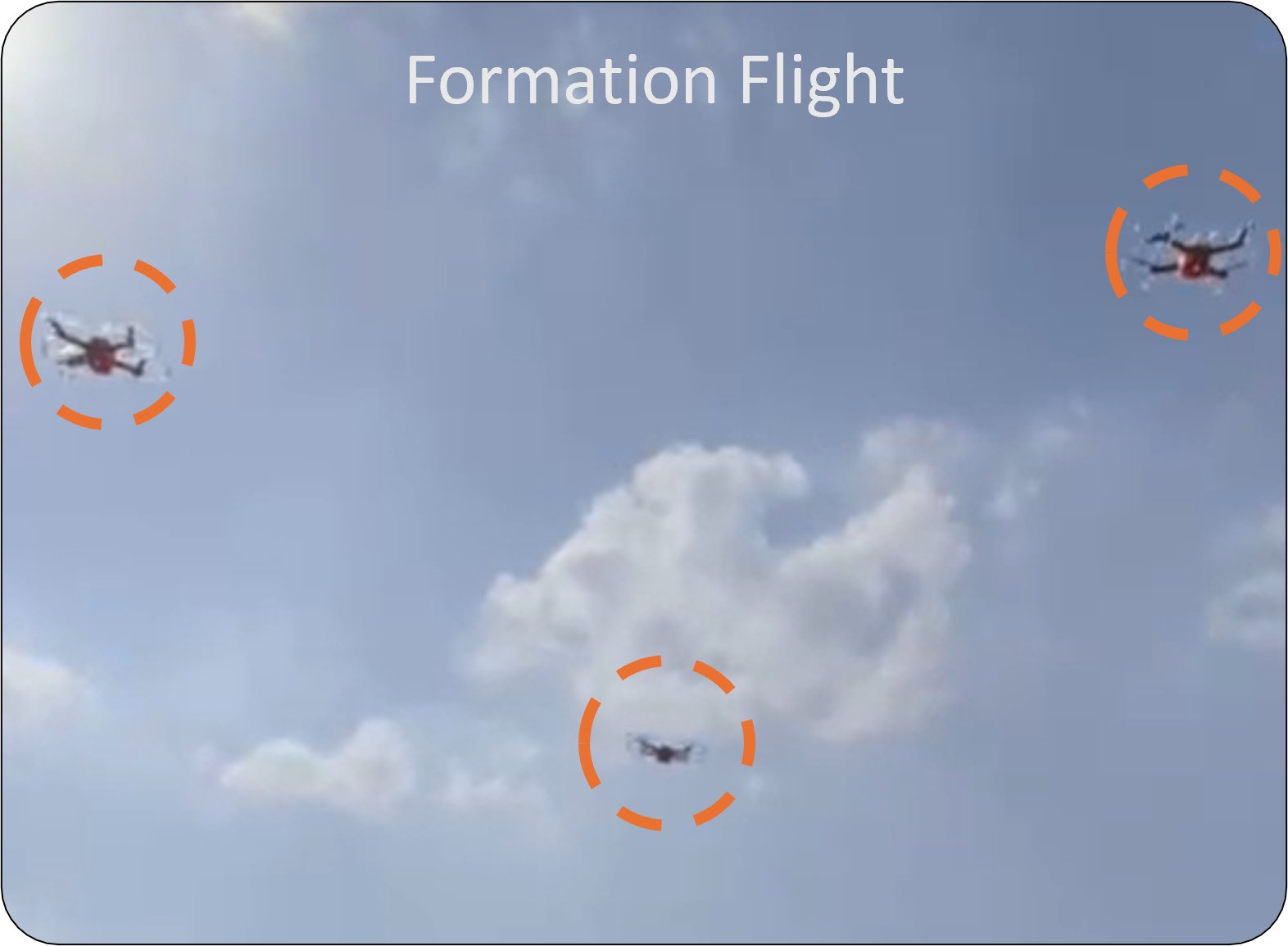}
    }
    \hspace{0.01\columnwidth}
    \subfloat[SDR-based GPS signal manipulation.
    \label{fig:gps_interference_device}]{
        \includegraphics[width=0.46\columnwidth]
        {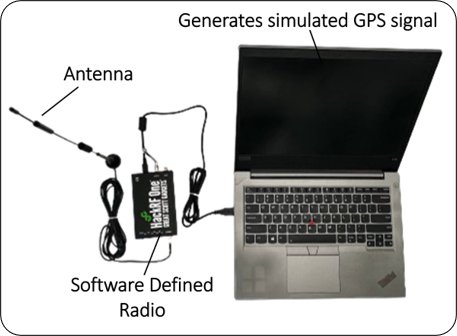}
    }
    \caption{Outdoor formation platform and SDR-based GPS manipulation system.}
    \label{fig:real_world_experiment}
\end{figure}

Three UAVs equipped with GPS, stereo cameras and IMUs for VIO, and UWB modules performed triangular-formation flight and planned transitions in open grassland. The desired triangle had a $3$~m side length, with a flight altitude of approximately $5$~m and a commanded speed below $0.5$~m/s. Each flight lasted $45$~s; GPS and UWB measurements were acquired at $10$~Hz, stereo images at $30$~Hz, and IMU measurements at $200$~Hz, with observations aligned to a $0.1$~s monitoring interval. Fig.~\ref{fig:real_world_experiment} shows the platform and GPS manipulation system, comprising a software-defined radio, transmitting antenna, and laptop.

\begin{figure}[ht]
    \centering
    \subfloat[Real-world trial I.
    \label{fig:real_trial_1}]{
        \includegraphics[width=0.94\columnwidth]{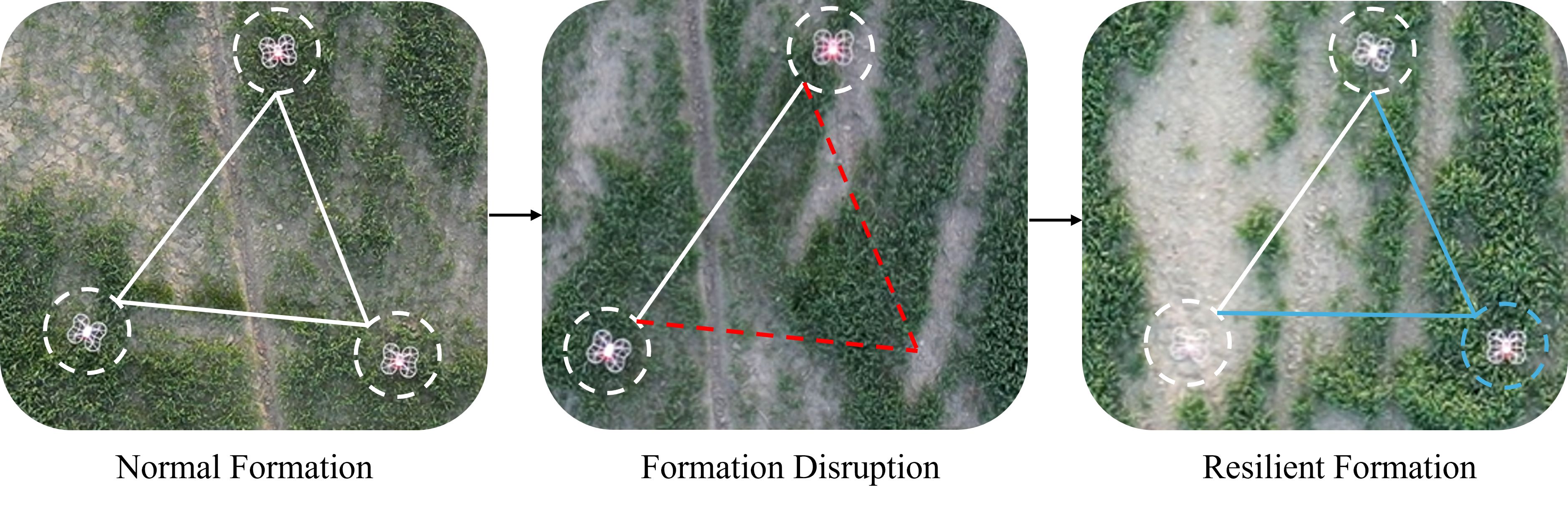}
    }\\[1mm]
    \subfloat[Real-world trial II.
    \label{fig:real_trial_2}]{
        \includegraphics[width=0.94\columnwidth]{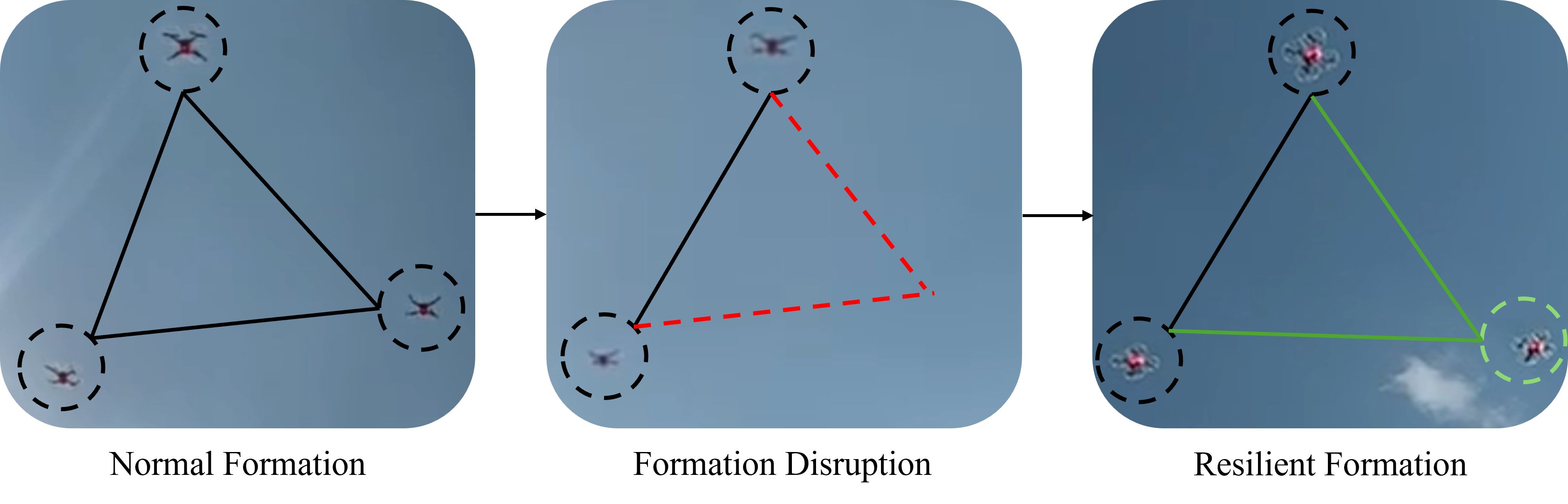}
    }
    \caption{Outdoor formation comparisons. From left to right: nominal flight, GPS corruption without FormationSense, and FormationSense-based GPS isolation.}
    \label{fig:formation_resilience_comparison}
\end{figure}

Following $10$~s of healthy initialization, GPS manipulation was scheduled from $15$ to $30$~s, targeting an approximately $1.5$~m position bias at the receiver output; the actual bias and affected UAVs were verified from GPS logs. Trial I used a gradual bias, while trial II used an intermittent bias. VIO and UWB were not targeted. Once an affected UAV was identified, its GPS measurement was retained for residual computation but excluded from the subsequent navigation update; the cooperative EKF continued using VIO, available UWB ranges, and unaffected GPS measurements. Receiver positions and fix status, per-UAV scores, alarm and isolation times, and independent reference trajectories were recorded for evaluation. Fig.~\ref{fig:formation_resilience_comparison} presents two trial sets, each comprising nominal, unmitigated-attack, and FormationSense-enabled conditions, for six outdoor flights in total.

\subsection{Result Analysis}

Complete flights are split before overlapping temporal windows are constructed. The multiscale FormationSense model is trained on 180 flights and selected on 48 validation flights. Operating points are calibrated on 80 additional balanced and 40 healthy flights, with weights and calibration settings fixed before testing. The primary suite contains 100 independent flights: 20 nominal and 20 per anomaly family, with five flights at each strength multiplier.

NIS~\cite{yoon2019towards}, RIDM-VAE~\cite{kim2025integrating}, and MST-BGCT~\cite{peng2024multiscale} are evaluated in matched environments under common calibration constraints covering all four anomaly families. To obtain comparable UAV-level GPS anomaly decisions, their output scores are combined at the decision level with GPS--VIO consistency. This score-level calibration introduces no additional trainable model and retains the original learned architectures and training objectives of RIDM-VAE and MST-BGCT. Validation selects original-score weights of $0.00$, $0.05$, and $0.15$ for NIS, RIDM-VAE, and MST-BGCT, respectively; the selected NIS configuration therefore uses GPS--VIO consistency alone under the present evaluation setting. The 95\% confidence intervals use 2,000 whole-flight bootstrap resamples stratified by scenario and strength, with matched environments resampled jointly for paired comparisons. Intervals condition on the selected checkpoints and calibration settings.

After a common 19-sample warm-up, F1, precision, and recall pool UAV--time decisions. Team false-alarm rate (FAR) is the flight-mean fraction of healthy steps with any alarm. New-event delay measures onset-to-alarm time, excluding missed events and pre-existing alarms. For an event with no GPS channel isolated before its first alarm, this delay precedes isolation feedback; other event delays may reflect earlier isolation decisions. The reported metrics characterize closed-loop detection--isolation performance rather than detector-only performance on fixed logs. During single-UAV attack steps, a missing alarm or a highest-scored alarm on a healthy UAV counts as incorrect identification; additional alarms are reflected in the UAV--time detection metrics. Multi-UAV identification requires an exact match between the alarmed and attacked sets, so both missing and additional alarms count as incorrect set identification.

FormationSense achieves F1 0.9791, precision 0.9975, and recall 0.9614 (Tab.~\ref{tab:fs_detection}). Compared with MST-BGCT under the common evaluation protocol, the strongest baseline by pooled F1, FormationSense improves F1 by 1.91 percentage points (paired 95\% interval [1.14, 2.86]), reduces FAR by 73.4\%, and shortens mean delay by 45.8\%. Exact affected-set accuracy rises from 93.36\% to 98.09\%. Single ID and Set ID evaluate different attack subsets and are therefore reported separately. All methods newly detect 234 of 235 node-level events, with no pre-existing alarms and one miss each; the gains concern closed-loop decision accuracy and timing. Delays below $0.1$~s average zero-step and delayed detections.

\begin{table}[ht]
\centering
\caption{Closed-loop detection and identification on 100 primary flights.}
\label{tab:fs_detection}
\begingroup
\fontsize{8}{9.5}\selectfont
\setlength{\tabcolsep}{2pt}
\renewcommand{\arraystretch}{1.10}
\begin{tabular*}{\columnwidth}{@{\extracolsep{\fill}}lrrrrr@{}}
\toprule
Method & F1 $\uparrow$ & \shortstack{FAR\\(\%) $\downarrow$} & \shortstack{Delay\\(s) $\downarrow$} & \shortstack{Single ID\\(\%) $\uparrow$} & \shortstack{Set ID\\(\%) $\uparrow$} \\
\midrule
\textbf{FormationSense} & \textbf{0.9791} & \textbf{0.267} & \textbf{0.091} & \textbf{86.84} & \textbf{98.09} \\
NIS$^\dagger$ & 0.9501 & 1.212 & 0.227 & 79.13 & 93.43 \\
RIDM-VAE$^\dagger$ & 0.9505 & 1.236 & 0.219 & 79.26 & 93.62 \\
MST-BGCT$^\dagger$ & 0.9600 & 1.003 & 0.168 & 83.58 & 93.36 \\
\bottomrule
\end{tabular*}
\endgroup
\par\smallskip
\parbox{\columnwidth}{\scriptsize F1 pools UAV--time decisions; FAR is the flight-mean team rate. Delay excludes missed and pre-existing events. Single/Set ID evaluate single-/multi-UAV attack steps. All methods: New/total $=234/235$, Pre $=0$, Missed $=1$. $\dagger$: evaluated using common score-level calibration; no additional trainable module is introduced. The validation-selected NIS configuration uses GPS--VIO consistency alone.}
\end{table}

\begin{figure}[ht]
\centering
\includegraphics[width=\columnwidth]{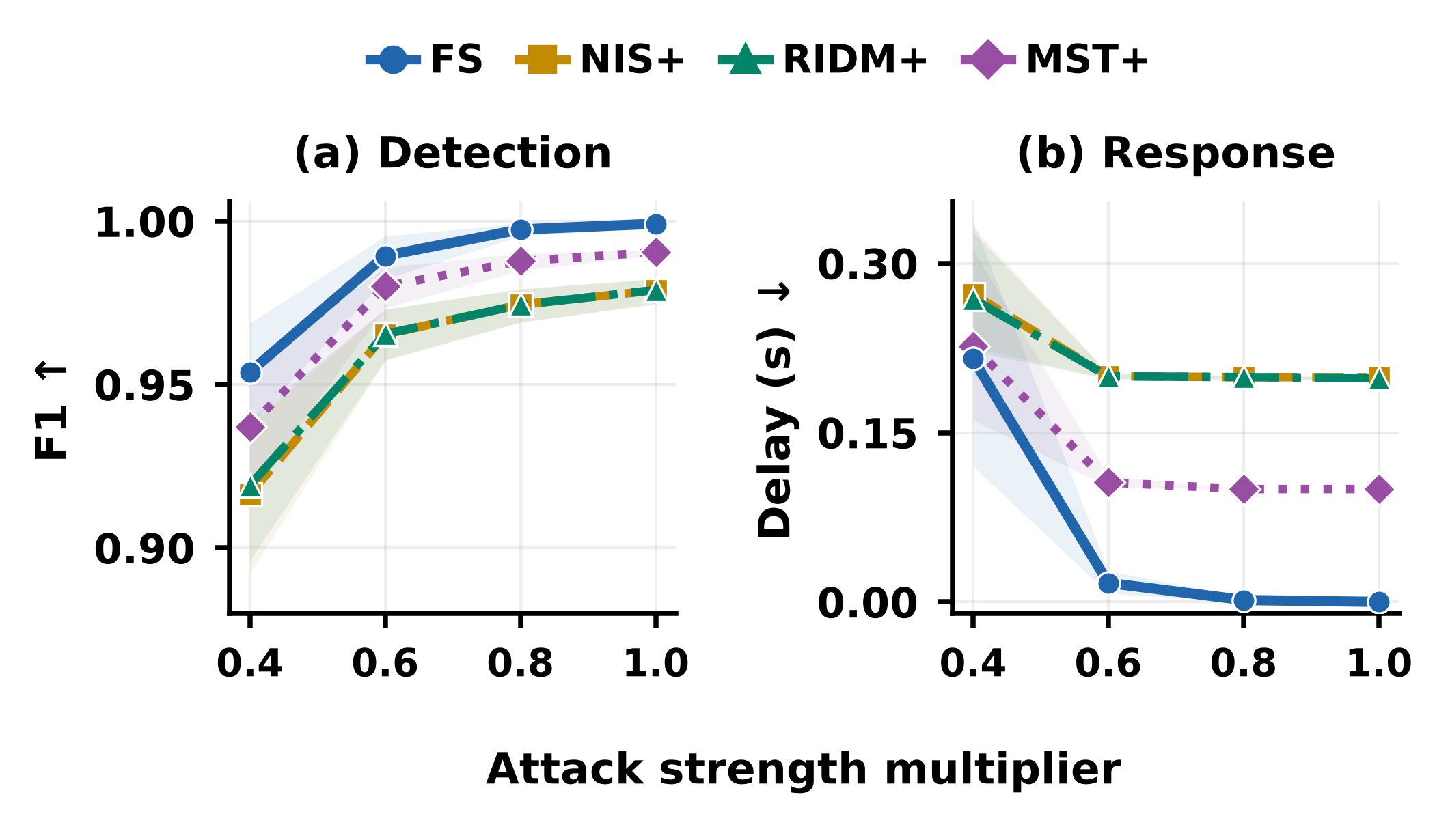}
\caption{Attack-strength sensitivity: (a) pooled F1 and (b) mean new-event delay. Each strength uses the same 40 independent environments. Shading: 95\% confidence intervals. Delay excludes missed and pre-existing events. FS: FormationSense; +: baseline evaluated using the common score-calibration protocol. Displayed F1 range: $[0.88,1.006]$.}
\label{fig:fs_detection}
\end{figure}

The independent sensitivity suite contains 40 environmental realizations, ten per anomaly family, reused across four strengths to yield 160 paired conditions (Fig.~\ref{fig:fs_detection}). FormationSense obtains F1-scores of 0.9538, 0.9894, 0.9975, and 0.9992 at multipliers $0.4$, $0.6$, $0.8$, and $1.0$. At $0.6$, its mean delay is 0.017~s versus 0.106~s for MST-BGCT under the common evaluation protocol. Pooled F1 is higher and conditional delay shorter across strengths, with smaller F1 gaps for stronger attacks. At $0.4$, FormationSense detects 117 of 119 events; the two misses are excluded from delay. Weak single-UAV anomalies remain difficult, so pooled gains do not imply superiority in every scenario.

Physical performance uses simulator truth, independently of the estimate-based monitor $M_k$. For true position $\mathbf p_{i,k}$, reference position $\mathbf r_{i,k}$, and formation edge set $\mathcal E$, instantaneous formation error is
\begin{equation}
\label{eq:fs_physical_truth}
E_k=
\sqrt{
\frac{1}{|\mathcal E|}
\sum_{(i,j)\in\mathcal E}
\left\|
(\mathbf p_{i,k}-\mathbf p_{j,k})
-
(\mathbf r_{i,k}-\mathbf r_{j,k})
\right\|_2^2
}.
\end{equation}
Flight formation RMS is $\sqrt{K^{-1}\sum_k E_k^2}$, and tracking RMSE is $\sqrt{(KN)^{-1}\sum_{k,i}\|\mathbf p_{i,k}-\mathbf r_{i,k}\|_2^2}$, where $N=3$ and $K$ is the sample count. Degraded duration is $\Delta t\sum_k\mathbb{I}[E_k>0.8\,\mathrm{m}]$. The $0.8$~m tolerance specifies the admissible RMS relative-position deviation for the evaluated formation task, assessed against nominal tracking variation. Episodes without tolerance violations are maintained; following a violation, recovery requires a continuous $2$~s return below tolerance.

\begin{figure}[ht]
\centering
\includegraphics[width=\columnwidth]{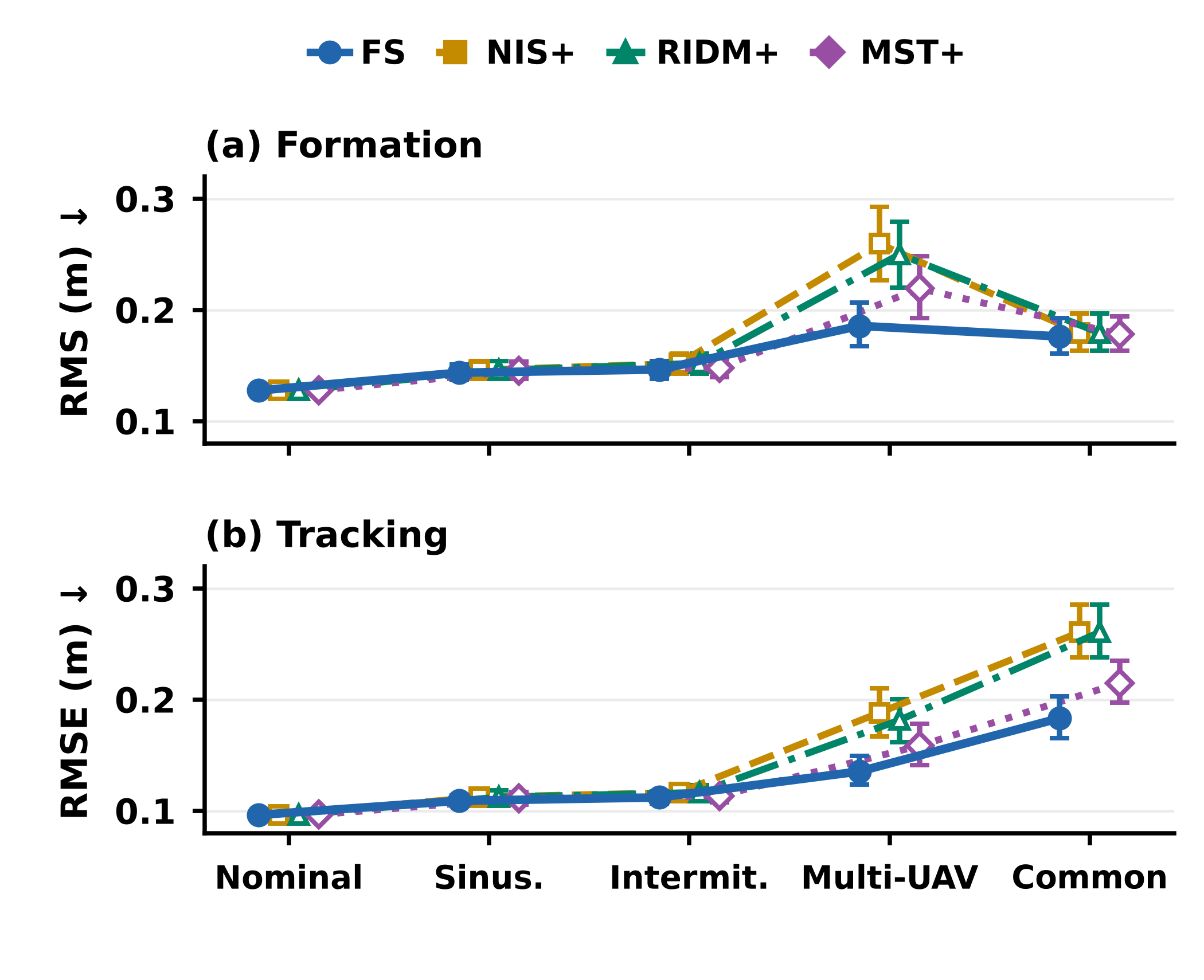}
\caption{Closed-loop accuracy across five primary scenarios: (a) formation RMS and (b) tracking RMSE. Each point averages 20 matched flights, with five per strength in attack scenarios. Error bars: 95\% confidence intervals. Both panels display $0.08$--$0.32$~m. Offset markers aid visibility; connecting lines do not imply interpolation.}
\label{fig:fs_formation}
\end{figure}

Under two-UAV attacks, FormationSense reduces mean formation RMS from 0.2192~m for MST-BGCT under the common evaluation protocol to 0.1856~m, a 15.3\% reduction (paired 95\% interval [11.4, 18.7]\%). Under common-mode attacks, tracking RMSE decreases from 0.2148~m to 0.1833~m, a 14.7\% reduction ([7.2, 20.5]\%). The common-mode formation-error difference is small, with its interval crossing zero: shared displacement can preserve the relative geometry monitored by $M_k$ and $M_k^{\mathrm{UWB}}$ while shifting the team from its reference. Nominal and several single-UAV conditions show smaller differences (Fig.~\ref{fig:fs_formation}).

Across 100 primary flights, FormationSense yields mean formation and tracking errors of 0.1558~m and 0.1272~m, versus 0.5440~m and 0.7725~m without isolation and 0.1263~m and 0.0965~m with attacks removed. All four methods have zero degraded duration and maintain the $0.8$~m tolerance in all 175 team attack episodes. Thus, the closed-loop methods prevent tolerance violations in these episodes, while FormationSense's advantage is improved formation and tracking accuracy within that tolerance. During these flights, $E_k^{\mathrm{rms}}=\sqrt{M_k}$ monitored the operational estimate's relative geometry, while $M_k^{\mathrm{UWB}}$ provided an available-range check of edge lengths; the truth-based $E_k$ independently evaluated physical formation performance.

Tab.~\ref{tab:fs_ablation} presents an auxiliary feature study using a separate 2,625-parameter detector. Local uses only the receiving UAV's GPS--VIO history; Peers additionally shares neighboring evidence; Formation further introduces multiscale UWB consistency and GPS/VIO substitution checks. All variants use the same network architecture, training and calibration protocol, estimator, and controller, without consuming EKF residuals. Under weak biases, Formation improves F1 by 19.57 percentage points over Local and 7.05 points over Peers. Under combined weak bias and high drift, the gain over Peers reaches 31.97 points, although absolute F1 remains 0.4234. These results demonstrate the value of combining neighboring evidence with formation-related cues in the auxiliary detector. The high-drift comparison also evaluates downstream navigation performance: at the original bias strength, formation/tracking errors increase by 29.97/53.58~mm relative to Local.

\begin{table}[ht]
\centering
\caption{Formation-information ablation in the dedicated study.}
\label{tab:fs_ablation}
\begingroup
\fontsize{8}{9.5}\selectfont
\setlength{\tabcolsep}{2pt}
\renewcommand{\arraystretch}{1.10}
\begin{tabular*}{\columnwidth}{@{\extracolsep{\fill}}lcccc@{}}
\toprule
Condition & Local & Peers & Formation &
\shortstack{$\Delta$F1 vs.\ Peers (pp)} \\
\midrule
Standard
& 0.9825 & 0.9773 & \textbf{0.9870}
& \shortstack{+0.96\\{\scriptsize [0.30,1.66]}} \\
Weak bias
& 0.6742 & 0.7993 & \textbf{0.8699}
& \shortstack{\textbf{+7.05}\\{\scriptsize [3.98,10.91]}} \\
High drift
& 0.9420 & 0.9406 & \textbf{0.9580}
& \shortstack{+1.74\\{\scriptsize [0.55,3.54]}} \\
Weak+drift
& 0.0641 & 0.1037 & \textbf{0.4234}
& \shortstack{\textbf{+31.97}\\{\scriptsize [22.28,41.28]}} \\
\bottomrule
\end{tabular*}
\endgroup
\par\smallskip
\parbox{\columnwidth}{\scriptsize
Entries are pooled F1 averaged over three training seeds.
The same 72 independent test environments are paired across four
conditions, yielding 288 conditions.
$\Delta$F1: Formation minus Peers; brackets: paired 95\% intervals
from 4,000 bootstrap resamples of training seeds and whole flights
stratified by scenario.
Weak bias uses a $0.25$ bias multiplier; High drift increases VIO
random-walk standard deviation from $0.035$ to
$0.10$~m/$\sqrt{\mathrm{s}}$; Weak+drift combines both changes.}
\end{table}

\begin{figure}[ht]
\centering
\includegraphics[width=\columnwidth]{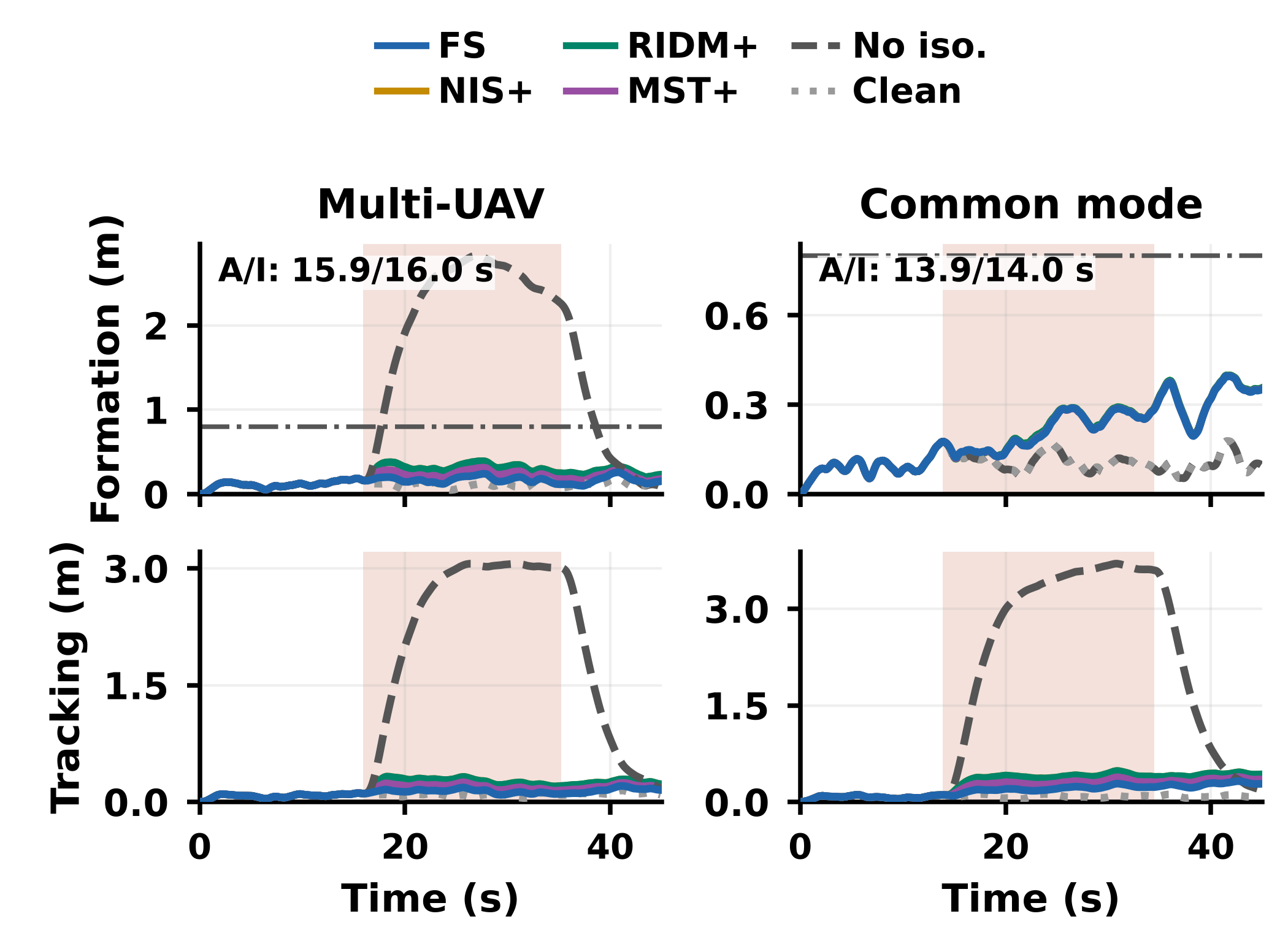}
\caption{Two-UAV and common-mode trial~0 at strength $1.0$. Top: true formation error; bottom: tracking RMS. Shading: attack intervals; dash-dotted lines: $0.8$~m tolerance; A/I: first affected-node alarm/isolation times for FS. Dashed/dotted curves: no-isolation/attack-removed references. Coincident curves overlap.}
\label{fig:fs_timehistory}
\end{figure}

Fig.~\ref{fig:fs_timehistory} shows fixed trial-0 two-UAV and common-mode responses at strength $1.0$. Isolation runs remain closer to the attack-removed reference, whereas the no-isolation reference develops substantial tracking error. The common-mode case distinguishes relative formation preservation from absolute tracking accuracy.

Latency is measured on an AMD Ryzen Threadripper PRO 5965WX 24-core CPU with two PyTorch threads and three serial repetitions, without concurrent experiment workers (Tab.~\ref{tab:fs_cost}). Detector timing includes method-specific evidence construction; cycle timing adds the shared EKF, feature builder, and controller. VIO image processing, communication, and logging are excluded. FormationSense uses 1,507 learned parameters and achieves detector/cycle p95 latencies of 0.440/0.980~ms, with the measured three-UAV cycle well within the $100$~ms monitoring period. The MST-BGCT configuration has a detector p95 latency 50.8 times that of FormationSense, while NIS remains less expensive. Mission-level false isolation captures the persistent effect of latched GPS exclusion. FormationSense falsely isolates GPS in 0/20 nominal and 1/20 healthy gust flights; NIS and RIDM-VAE have none in either suite. The findings establish low computational cost and accurate closed-loop operation for the evaluated three-UAV configuration and sensor conditions.

\begin{table}[ht]
\centering
\caption{Serial CPU cost and healthy-flight false isolation.}
\label{tab:fs_cost}
\begingroup
\fontsize{8}{9.5}\selectfont
\setlength{\tabcolsep}{2pt}
\renewcommand{\arraystretch}{1.10}
\begin{tabular*}{\columnwidth}{@{\extracolsep{\fill}}lrrrr@{}}
\toprule
Method & Params & \shortstack{Detector\\p95 (ms)} & \shortstack{Cycle\\p95 (ms)} & \shortstack{FI flights\\Nom./wind} \\
\midrule
\textbf{FormationSense} & 1,507 & 0.440 & 0.980 & 0/20; 1/20 \\
NIS$^\dagger$ & 0 & 0.060 & 0.568 & 0/20; 0/20 \\
RIDM-VAE$^\dagger$ & 30,641 & 0.989 & 1.475 & 0/20; 0/20 \\
MST-BGCT$^\dagger$ & 63,619 & 22.384 & 22.911 & 1/20; 0/20 \\
\bottomrule
\end{tabular*}
\endgroup
\par\smallskip
\parbox{\columnwidth}{\scriptsize Params: executed learned parameters. Timing: mean p95 over three serial runs with two PyTorch threads; scope defined in text. MST uses ten posterior samples. FI counts flights with any falsely isolated GPS channel among 20 nominal and 20 separate healthy gust flights. $\dagger$: evaluated using the common task-specific score-calibration protocol.}
\end{table}

\section{CONCLUSION}

This paper presented FormationSense, a lightweight formation-aware framework for anomaly detection and resilient monitoring in multi-UAV systems. By integrating local estimation residuals with inter-UAV geometric consistency, FormationSense detects anomalies, identifies compromised UAVs, and monitors formation integrity through a causal temporal network. Confirmed anomalies trigger GPS measurement isolation and resilient state estimation, enabling the existing controller to maintain formation operation. Simulations with triangular and square formations and outdoor three-UAV experiments under GPS interference demonstrate the effectiveness and practical applicability of the proposed framework. Future work will consider broader attack types, adaptive sensor reintegration, and larger formations with time-varying topologies.

\bibliographystyle{IEEEtran}
\bibliography{reference}

\end{document}